\documentclass[11pt]{article}

\usepackage[T1]{fontenc}
\usepackage[utf8]{inputenc}
\usepackage{lmodern}
\usepackage[margin=1in]{geometry}
\usepackage{microtype}
\usepackage{amsmath,amssymb}
\usepackage{booktabs}
\usepackage{tabularx}
\usepackage{multirow}
\usepackage{xcolor}
\usepackage{fancyvrb}
\usepackage{tikz}
\usetikzlibrary{arrows.meta,positioning,fit,calc}
\usepackage{caption}
\usepackage[numbers,sort&compress]{natbib}
\PassOptionsToPackage{hyphens}{url}
\usepackage[hidelinks]{hyperref}

\newcommand{\best}[1]{\textbf{#1}}
\newcommand{\rdn}{ReDefiNER}
\newcommand{\none}{\varnothing}
\newcommand{\dev}{$^{\ast}$}
\fvset{fontsize=\footnotesize,baselinestretch=0.95}
\title{\rdn: Rule-Defined Named Entity Recognition}
\author{Cibe Hariharan Kumaresan\\[2pt]
  Jungroo AI Labs\\[2pt]
  \texttt{cibe@jungroo.com}
  \and
  Sethuraman T A\\[2pt]
  Jungroo AI Labs\\[2pt]
  \texttt{sethu@jungroo.com}}
\date{December 2026}

\begin{document}
\maketitle

\begin{abstract}
In real-world entity extraction, the entity types, the span boundaries and the way overlapping types are resolved
differ from one application to another, and they keep changing as the requirements change. In this work, we present
\rdn, a 0.8B-parameter non-generative model which extracts and labels exact character spans as per a plain-English
\emph{rulebook} consisting of entity types with one-line descriptions, numbered rules, precedence rules and
exclusions. A Qwen3.5-0.8B backbone encodes the rulebook once, with a marker after the section of each type, and its
states are reused for all subsequent texts. Each input text is given twice, so that under causal attention the second
copy has seen the complete text; a span head scores all spans of up to 16 tokens in this copy, and a label head
matches every span with the marker states. The rulebook can be edited at inference time without changing the
weights, though how well a rule is followed depends on the rule. With GoLLIE's guidelines converted into rulebooks,
\rdn{} obtains an unweighted mean F1 of 59.8 over GoLLIE's 13 NER datasets, as against 58.1 reported for GoLLIE 34B.
Since the test scores of the seven CrossNER and MIT sets were used while selecting the released checkpoint, we also
report the other six sets separately, where \rdn{} gets 48.0 as against 55.7. With rulebooks revised on development
data, the 13-set mean goes up to 67.9 with the same weights. Rules which go against common entity-type associations,
for example ``only revenue amounts, not every amount'', often failed in our experiments. The weights, code and all
rulebooks used in this paper are released under Apache-2.0.
\end{abstract}

\section{Introduction}

Named entity recognition, as it is used in practice, rarely follows the label set of a benchmark. Consider a
customer-support team: it wants refund amounts to be kept separate from charges, its own company name to be ignored,
and digit-only codes to be treated as tracking numbers even when the customer calls them order numbers. A privacy
team reading the same ticket, on the other hand, wants names, account numbers and phone numbers. Such requirements are
normally written down as annotation guidelines, and they change over time.

Existing models handle this problem in three ways, and each has its own cost. \emph{Open-type encoders} such as
GLiNER \citep{zaratiana2024gliner} and NuNER \citep{bogdanov2024nuner} take one label string per type, either a name
or a short description; the checkpoints we evaluated do not have a separate input for rules on boundaries, exclusions
or conflicts between types. \emph{Guideline-following generative models} such as GoLLIE \citep{sainz2024gollie},
SLIMER \citep{zamai2024slimer} and KnowCoder \citep{li2024knowcoder} do read guidelines, but the compared checkpoints
have 7B to 34B parameters and generate the answer token by token. \emph{Hosted frontier LLMs} gave the best scores in
our comparison (Section~\ref{sec:frontier}), but they have usage charges and mean API latencies of 2.2 to 16.8
seconds. Also, they send the text to an external service, which may not be acceptable for organizations that need
local processing.

\rdn{} is designed for the case in between: a model small enough to run on a CPU and controlled by guidelines
written in plain English. It gives up some accuracy with respect to frontier LLMs in exchange for latency, cost and
the option of running in-house. The main contributions of this work are:
\begin{itemize}
  \setlength\itemsep{1pt}
  \item a rulebook format with typed sections, numbered rules, precedence rules and exclusions
    (Section~\ref{sec:rulebook});
  \item a non-generative architecture which encodes the rulebook once with a decoder backbone and keeps its states,
    reads token states from a repeated copy of the text as in echo embeddings \citep{springer2025repetition}, and
    scores every candidate span against per-type marker states (Section~\ref{sec:model});
  \item an evaluation against research models in their published settings, along with a record of which test sets
    were used during development, and against five frontier LLMs given the same rulebooks, with measured latency and
    estimated cost (Section~\ref{sec:eval});
  \item an analysis of which kinds of rules changed the output of the model in our experiments and which did not
    (Section~\ref{sec:analysis}).
\end{itemize}
The model, the \texttt{redefiner} Python package and all the rulebooks are released under Apache-2.0.\footnote{Model:
\url{https://huggingface.co/jungroo-ai/redefiner-0.8b}; code: \url{https://github.com/jungroo-ai/redefiner}, release
v1.0.7; package: \texttt{pip install redefiner==1.0.7}.}

\section{Related work}

\paragraph{Open-type NER.} GLiNER \citep{zaratiana2024gliner} matches span representations from a bidirectional
encoder with embeddings of type names, while NuNER \citep{bogdanov2024nuner} pre-trains a token-level encoder on
LLM-annotated data. UniversalNER \citep{zhou2024universalner}, InstructUIE \citep{wang2023instructuie} and GNER
\citep{ding2024gner} formulate open NER as a generation task. All these models take a type name and, at most, a short
description.

\paragraph{Guideline-following extraction.} GoLLIE \citep{sainz2024gollie} represents annotation guidelines as
Python class docstrings and fine-tunes code LLMs to follow them; KnowCoder \citep{li2024knowcoder} uses a similar
code schema. SLIMER \citep{zamai2024slimer} prompts the model with definitions and guidelines. \rdn{} also uses
guidelines, but it replaces generation with span scoring over a cached encoding of the rulebook. B2NER
\citep{yang2025b2ner} learns a universal taxonomy across datasets; the English results we compare with use label
names, though its paper separately studies guideline-based prompting. Table~\ref{tab:instruct} makes these input
conditions explicit.

\paragraph{Decoder models as encoders.} With causal attention, the state of a token depends only on the text to its
left. Echo embeddings \citep{springer2025repetition} repeat the input and read the second copy, whose states have seen
the whole input; LLM2Vec \citep{behnamghader2024llm2vec} instead enables bidirectional attention and adapts the model
using masked next-token prediction and contrastive training. \rdn{} follows the repetition of echo embeddings, but
applies it to token and span states for extraction instead of a pooled sentence embedding.

\paragraph{Components and contribution.} Span representations built from endpoint states and a width embedding were
introduced for end-to-end coreference resolution \citep{lee2017coref}, and GLiNER also builds spans from endpoint
states. Reusing the attention states of a shared prompt prefix is a known technique in LLM serving
\citep{gim2024promptcache}. Our contribution is to combine these for rulebook-conditioned extraction: the rulebook
format, the per-type marker states against which the label head matches spans, and the evaluation.

\paragraph{Rule-steered encoders.} Liquid AI's Policy-Linter \citep{liquid2026policylinter} also takes free-text
rules at inference time and scores each token against each rule. We compare with it in Section~\ref{sec:opener}.

\section{Rulebooks}
\label{sec:rulebook}

A rulebook is a plain-text document with one section for every entity type (Figure~\ref{fig:ticket}). Each
\texttt{[TYPE]} section has a one-line \texttt{[DESCRIPTION]} followed by any number of rule lines, which are usually
numbered (\texttt{TK1}, \texttt{RE1}) and are often written as \texttt{"query" -> span} examples. General rules come
first and apply to all types; a \texttt{[PRECEDENCE]} block decides which type wins when two types fit; and a final
\texttt{[NOT\_AN\_ENTITY]} section lists what should never be labelled. Two equivalent layouts are supported: a
\emph{uniform} layout, where the opening \texttt{[RULES]} header is on its own line and exclusions are given as a
\texttt{[TYPE] NOT\_AN\_ENTITY} section, and the \emph{compact} layout shown in Figure~\ref{fig:ticket}.

The model has two modes. In \emph{extract} mode it returns non-overlapping spans, each with a type from the rulebook,
exact character offsets and a confidence. In \emph{label} mode it takes spans given by the caller and returns a type
for each span, along with the probabilities of the other types.

\begin{figure}[t]
\centering
\begin{minipage}[t]{0.465\linewidth}
\begin{Verbatim}[commandchars=\\\{\}]
[RULES] Extract every entity of the supplied
types. Return exact spans from the text.
\textcolor{teal}{G1 When two types fit, the precedence}
\textcolor{teal}{rules below decide.}
\textcolor{teal}{[PRECEDENCE]}
\textcolor{teal}{P1 Format decides, whatever the customer}
\textcolor{teal}{calls it: letters and digits is ORDER_ID;}
\textcolor{teal}{digits only is TRACKING_NO.}
[TYPE] PERSON
[DESCRIPTION] A person's name.
  \textit{... ORGANIZATION, PLAN, DATE, AMOUNT ...}
[TYPE] ORDER_ID
[DESCRIPTION] An order code of letters and
digits.
OI1 "order KP4821" -> "KP4821".
[TYPE] TRACKING_NO
[DESCRIPTION] A parcel tracking number
of digits only.
TK1 "tracking 778812345" -> "778812345".
[TYPE] REFUND
[DESCRIPTION] An amount the customer
asks to get back.
RE1 "please refund $25" -> "$25"; "credit back
$300" -> "$300".
[NOT_AN_ENTITY]
NE1 Our own company name, "ShopEasy".
\end{Verbatim}
\end{minipage}\hfill
\begin{minipage}[t]{0.51\linewidth}
\vspace{2pt}
\small\textit{Hello ShopEasy, Rahul Mehta here. I was billed \$49 for the Pro plan on 12 June and again on 13 June.
Order KQ7731 is stuck and order number 90817263 hasn't moved. Please refund \$49.}\par\medskip
\footnotesize\setlength{\tabcolsep}{3.5pt}
\begin{tabular}{@{}lllll@{}}
\toprule
Span & (a) & (b) & (c) & (d) \\
\midrule
ShopEasy & ORG .92 & ORG .89 & -- & -- \\
\$49 (billed) & AMT .95 & AMT .82 & AMT .76 & AMT .64 \\
KQ7731 & REF .78 & REF .75 & ORD .76 & ORD .74 \\
90817263 & REF .69 & REF .66 & ORD .60 & \textbf{TRK .88} \\
\$49 (refund) & AMT .97 & \textbf{RFD .98} & RFD .99 & RFD .98 \\
\bottomrule
\end{tabular}\par\medskip
\raggedright
(a) types PERSON, ORGANIZATION, PLAN, DATE, AMOUNT and one REFERENCE type; (b) adds REFUND; (c) adds the
\texttt{[NOT\_AN\_ENTITY]} line and splits REFERENCE into ORDER\_ID and TRACKING\_NO, without G1 and P1;
(d) the full rulebook on the left. The person, plan and dates are found in every run. ORG: ORGANIZATION, AMT: AMOUNT,
REF: REFERENCE, ORD: ORDER\_ID, TRK: TRACKING\_NO, RFD: REFUND.
\end{minipage}
\caption{A rulebook in the compact layout (left; the lines in colour form the precedence rule, long lines are wrapped
and four type sections are not shown) and the output of the released int8 model on one support ticket as the rulebook
grows (right). Each cell gives the type and the confidence. The customer calls 90817263 an order number; it becomes a
tracking number only because of the precedence rule P1. The model is not retrained between the runs.}
\label{fig:ticket}
\end{figure}

\section{Model}
\label{sec:model}

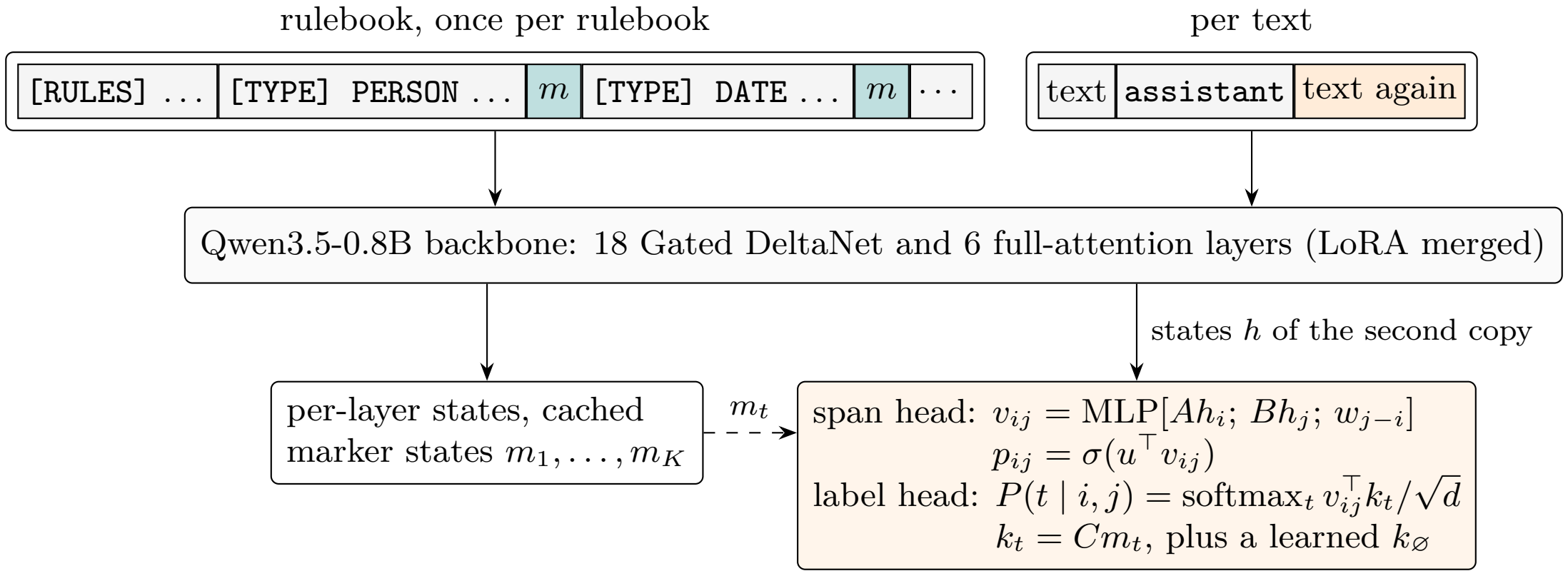
\begin{figure}[t]
\centering
\begin{tikzpicture}[
  font=\footnotesize, >=Stealth, node distance=4mm,
  box/.style={draw, rounded corners=2pt, align=center, inner sep=4pt, minimum height=7mm},
  tok/.style={draw, fill=gray!8, inner sep=2pt, minimum height=5mm, align=center},
  mk/.style={draw, fill=teal!25, inner sep=2pt, minimum height=5mm, minimum width=5mm}]

  \node[tok] (r1) {\texttt{[RULES]} \dots};
  \node[tok, right=0mm of r1] (r2) {\texttt{[TYPE] PERSON} \dots};
  \node[mk, right=0mm of r2] (m1) {$m$};
  \node[tok, right=0mm of m1] (r3) {\texttt{[TYPE] DATE} \dots};
  \node[mk, right=0mm of r3] (m2) {$m$};
  \node[tok, right=0mm of m2] (r4) {\dots};
  \node[box, fit=(r1)(r4), inner sep=3pt, label={[font=\footnotesize]above:rulebook, once per rulebook}] (rb) {};

  \node[tok, right=6mm of r4] (q1) {text};
  \node[tok, right=0mm of q1] (q0) {\texttt{assistant}};
  \node[tok, right=0mm of q0, fill=orange!15] (q2) {text again};
  \node[box, fit=(q1)(q2), inner sep=3pt, label={[font=\footnotesize]above:per text}] (qb) {};

  \node[box, fill=gray!4, below=7mm of $(rb.south)!0.5!(qb.south)$, minimum width=12.6cm]
    (bb) {Qwen3.5-0.8B backbone: 18 Gated DeltaNet and 6 full-attention layers (LoRA merged)};
  \draw[->] (rb.south) -- (rb.south |- bb.north);
  \draw[->] (qb.south) -- (qb.south |- bb.north);

  \node[box, below=9mm of bb.south west, anchor=north west, align=left, xshift=8mm] (cache)
    {per-layer states, cached\\ marker states $m_1,\dots,m_K$};
  \node[box, below=9mm of bb.south east, anchor=north east, fill=orange!8, align=left, xshift=-8mm] (heads)
    {span head: $v_{ij}=\mathrm{MLP}[Ah_i;\,Bh_j;\,w_{j-i}]$\\
     \hphantom{span head: }$p_{ij}=\sigma(u^{\top}v_{ij})$\\
     label head: $P(t \mid i,j)=\mathrm{softmax}_t\, v_{ij}^{\top}k_t/\sqrt{d}$\\
     \hphantom{label head: }$k_t = Cm_t$, plus a learned $k_{\none}$};
  \draw[->] (cache.north |- bb.south) -- (cache.north);
  \draw[->] (heads.north |- bb.south) -- node[right, font=\scriptsize]{states $h$ of the second copy} (heads.north);
  \draw[->, dashed] (cache.east) -- node[above, font=\scriptsize]{$m_t$} (cache.east -| heads.west);
\end{tikzpicture}
\caption{\rdn{} reads the rulebook once and caches the states of the backbone; every text continues from these
states. A learned marker embedding follows the section of each type, and its final state represents that type. The
text is given twice so that, under causal attention, every token of the second copy has seen the whole text, as in
echo embeddings \citep{springer2025repetition}. The heads read only the second copy.}
\label{fig:arch}
\end{figure}

\paragraph{Backbone and input layout.} The text backbone is initialised from \texttt{Qwen/Qwen3.5-0.8B}
\citep{qwen35}, that is, the checkpoint with both pre-training and post-training, and not the separately released
\texttt{-Base} variant. It has 24 decoder layers, out of which 18 are Gated DeltaNet linear-attention layers
\citep{yang2025gateddeltanet} and 6 are full-attention layers, with a hidden size of 1,024. The rulebook is placed in
a system turn, and a learned marker embedding is inserted after the section of each type. A query is a user turn
containing the text, followed by an empty assistant turn and then the same text once again (Figure~\ref{fig:arch}).
As attention is causal, the token states of the first copy see only the text to their left, whereas the second copy
sees the whole of the first, so its states have context from both sides. This is the repetition used in echo
embeddings \citep{springer2025repetition}, applied here to token states. The heads read only the second copy.

\paragraph{Rulebook caching.} The rulebook is passed through the backbone only once, in chunks of 1,024 tokens, so
that the peak memory does not grow quadratically with its length. We store the state of every layer at the end of the
rulebook (keys and values for the full-attention layers, and the convolution and recurrent states for the DeltaNet
layers), along with the final hidden states at the $K$ marker positions, $m_1,\dots,m_K$. Every query continues from
these states; hence the hidden states of the rulebook are not recomputed for each text, and a batch of texts shares a
single rulebook encoding. However, the cost of a query still depends on the rulebook: the six full-attention layers
attend over the cached keys and values, so query time and cache memory increase with the rulebook length, and every
text is processed twice.

\paragraph{Span head.} Given the token states $h_1,\dots,h_n$ of the second copy, every span $(i,j)$ with
$0 \le j-i < 16$ is represented as
\begin{equation}
  v_{ij} = \mathrm{MLP}\big([A h_i;\; B h_j;\; w_{j-i}]\big) \in \mathbb{R}^{512},
\end{equation}
where $A$ and $B$ are linear projections, $w$ is a width embedding and the MLP has a single GELU layer. The
probability that the span exists is $p_{ij} = \sigma(u^\top v_{ij} + b)$.

\paragraph{Label head.} The marker state of each type is projected into the span space as $k_t = C m_t$, and a
learned vector $k_{\none}$ represents ``none of these types''. The type distribution of a span is given by
\begin{equation}
  P(t \mid i,j) = \mathrm{softmax}_{t \in \{1..K,\none\}} \big( v_{ij}^\top k_t / \sqrt{512} \big).
\end{equation}
Since the types enter the model only through their marker states, the number of types and their names can be chosen
freely at inference.

\paragraph{Decoding.} Spans with $p_{ij} > \tau$ (0.5 by default) are taken as candidates and are visited in
decreasing order of $p_{ij}$. A candidate which overlaps an already selected span is skipped. Otherwise, it is
assigned the type with the highest logit after a constant $\beta$ (2 by default) is subtracted from the $\none$
logit; this allows borderline spans to get a type instead of being dropped. If the type is still $\none$, the
candidate is discarded and does not block the later candidates; otherwise it is kept. The confidence we report is
$p_{ij}\,P(t \mid i,j)$, computed without $\beta$, so it can be lower than $\tau$. In label mode, every given span is
assigned the most probable type under $P(t \mid i,j)$. Texts longer than 256 tokens are split into windows which
overlap by one-eighth and are cut after the end of a sentence wherever possible.

\paragraph{Loss.} The backbone is adapted using LoRA \citep{hu2022lora} of rank 32 ($\alpha = 64$, no dropout) on the
projections of the attention, DeltaNet and MLP blocks, while the heads, the marker embedding and $k_{\none}$ are
trained fully. The loss for a single text is
\begin{equation}
  \mathcal{L} = \overline{\mathrm{BCE}}\big(p_{ij}, 1\big)_{(i,j)\in G}
  + \overline{\mathrm{BCE}}\big(p_{ij}, 0\big)_{(i,j)\in R}
  + \overline{\mathrm{CE}}\big(P(\cdot \mid i,j),\, y_{ij}\big)_{(i,j)\in G \cup N},
\end{equation}
where $G$ is the set of gold spans, $U$ is the set of spans that an LLM audit marked as probably missing annotations
(empty for most examples), $R$ contains all the other candidate spans outside $G \cup U$, and $N$ is the set of
$\max(2, 2|G|)$ spans from $R$ with the highest $p_{ij}$ (all of $R$ if it has fewer), whose target $y_{ij}$ is
$\none$; the bars denote means. Thus the spans in $U$ are counted neither as positives nor as negatives. Taking the
mean of the positives and the negatives separately prevents the large number of negative spans from dominating the
few positive ones, and the hard negatives train the label head to reject spans about which the span head is unsure.
After training, the LoRA weights are merged into the backbone.

\paragraph{Training data.} We build rule-following supervision on top of existing source texts and annotations;
here, the term synthetic refers to the generated rulebooks and the transformed labels, and not to all the underlying
texts. The sources are the English utterances of MASSIVE \citep{fitzgerald2022massive}, the supervised training split
of Few-NERD \citep{ding2021fewnerd}, the annotated texts of NuNER \citep{bogdanov2024nuner}, the open-type
\texttt{pile-mistral-v0.1} corpus,\footnote{\url{https://huggingface.co/datasets/urchade/pile-mistral-v0.1}}
and an in-house human-resources corpus built by us, which contains no real employee records and was used as the base
for generated rule-following examples. Every example pairs a text with a rulebook and the spans which follow from that
rulebook. Programmatic edits add, remove, retype, extend or shrink annotations, and paired examples change one rule
along with the labels it affects. Language models were used to generate parts of the rulebook text and to audit
labels. The training log of the final stage has 193,859 rows after applying the source caps; since a text can appear
with different rulebooks, this is not the number of unique texts. The constructed corpus is not released. The
Few-NERD training exposure is relevant for the S1MB comparison (Section~\ref{sec:s1mb}), and we do not claim a full
audit of train--test overlap across all the sources.

\paragraph{Training recipe.} Training was done in three stages, each starting from the previous one: (1) from the
Qwen checkpoint above, 2 epochs and 25,518 steps with learning rates of $10^{-4}$ for LoRA and $10^{-3}$ for the
heads; (2) 1 epoch and 22,711 steps with half of these rates, adding examples whose rulebooks give only one-line
descriptions or type names; and (3) 1 epoch and 25,727 steps (6,432 optimiser updates) with the same rates, adding
open-type examples with type names only and replaying a part of the earlier data. One step has up to 32 texts which
share a rulebook, and gradients are accumulated over four steps. All the stages use AdamW ($\beta_1 = 0.9$,
$\beta_2 = 0.98$, no weight decay), gradient clipping at 1.0, 50 warm-up updates followed by cosine decay to 10\% of
the peak rate, seed 0, and texts truncated to 160 tokens. Stage 3 was run twice, once with names-only rulebooks and
once with one-line definitions added to about half of the open-type rulebooks. The names-only arm and the decoder
bias were selected on dev data, and the released weights are the final state of that arm, without any selection among
its intermediate checkpoints. The separate decision to release this model in place of its predecessor was made using
benchmark test scores (Table~\ref{tab:exposure}). The pre-training data of the backbone, and of the LLMs used to
generate parts of the training data, is not known to us and may contain the evaluation datasets.

\paragraph{Release format.} All the linear layers of the backbone and the token embedding are stored in int8 with one
fp32 scale per output channel (per row for the embedding), and the computation is done in fp32. The file size is
0.77 GB and the peak memory on a CPU is about 2 to 2.6 GB. On CPU builds of PyTorch without MKL-DNN, the depthwise
causal convolution of the DeltaNet layers fell back to a slow kernel, which took 6.3 of the 7.3 seconds per query on
an Apple M2; the package replaces it with shifted multiply-adds (maximum difference of about $2\times10^{-6}$), which
brings a warm query down to about 0.5 seconds.

\section{Evaluation}
\label{sec:eval}

\paragraph{Settings.} Unless mentioned otherwise in a section, all \rdn{} numbers use a single fixed setting: int8
weights, $\tau = 0.5$, $\beta = 2$, a 256-token query window and a 16-token span limit, run on one NVIDIA A10. $\beta$
was selected on a dev calibration split before any of the evaluations below, and $\tau$ is the default value. Nothing
is tuned for individual benchmarks, except in the sections where the rules were revised on dev. Baseline numbers are
published results unless they are marked as our runs. The package on an Apple M2 CPU reproduces the A10 runs: 68.1
vs.\ 68.1 F1 on CrossNER AI (428 of 431 sentences identical) and 71.8 vs.\ 71.8 accuracy on S1MB Few-NERD (358 of 358
labels identical).

\paragraph{Scoring.} Every NER score is a micro-F1 within one dataset, and every summary is an unweighted mean of the
per-dataset micro-F1 and not a single pooled micro-F1. Tables~\ref{tab:gollie} and~\ref{tab:tuned} use GoLLIE's
scorer: in each sentence, a predicted (type, span text) pair matches an unused gold pair which has the same type and
the same text after lower-casing and trimming. Since it does not compare offsets, a string occurring twice is matched
by count and not by position. If the same predictions are instead scored by exact character offsets and type, the
13-set means change by 0.02 (Table~\ref{tab:gollie}) and 0.04 F1 (Table~\ref{tab:tuned}), and no dataset changes by
more than 0.17. Table~\ref{tab:instruct} repeats the runs of Table~\ref{tab:gollie}. Table~\ref{tab:opener} and the
frontier comparison use exact character offsets and type; BUSTER uses the evaluator of UniNER, as per the protocol of
SLIMER; and S1MB is scored as accuracy over the given spans. Published baselines were scored with their own code.

\subsection{What informed development}

Table~\ref{tab:exposure} lists the data which informed each development decision: the design of the training data,
the configuration chosen on dev, and the selection of the release checkpoint using test scores. The test scores of
seven of the 13 GoLLIE sets (CrossNER and MIT) and of both S1MB tasks were used in deciding which checkpoint to
release. Hence, the scores reported on these sets are development results and should not be read as an independent
estimate of generalisation; choosing the final training arm and the decoder bias on dev does not change this. The
other six GoLLIE sets and BUSTER were run for the first time only after the checkpoint was fixed, and the later
rulebook adaptation is reported separately. As the constructed corpus is not available, readers cannot audit the
overlap independently. In the tables that follow, the sets used in release selection are marked with \dev.

\begin{table}[!htbp]
\centering\small
\begin{tabularx}{\linewidth}{@{}>{\raggedright\arraybackslash}p{0.34\linewidth}>{\raggedright\arraybackslash}X@{}}
\toprule
Decision & Informed by \\
\midrule
Training-data design and recipe & Internal rule-following dev and test suites; a public-NER error analysis of an
earlier checkpoint motivated short-schema training examples. The available records do not say which split that
analysis used. \\
Release choice over the predecessor & CrossNER, MIT and S1MB test scores of the candidate and predecessor. \\
Final-stage arm and $\beta$ & Dev data only, before the separate release choice above. \\
GoLLIE rulebooks (Table~\ref{tab:gollie}) & Fixed before any prediction. \\
Revised rulebooks (Table~\ref{tab:tuned}, BUSTER) & Dev data. One earlier version each was also scored on test for
Broad Twitter, HarveyNER, E3C and WikiEvents, and seven BUSTER rewrites were. \\
Thresholds of our baseline runs (Table~\ref{tab:opener}) & The CrossNER and MIT dev sets. \\
\bottomrule
\end{tabularx}
\caption{What informed each development decision. FabNER, MultiNERD, Broad Twitter, HarveyNER, E3C, WikiEvents and
BUSTER were first run after the checkpoint was fixed.}
\label{tab:exposure}
\end{table}

\subsection{GoLLIE's guidelines on GoLLIE's 13 NER datasets}

GoLLIE \citep{sainz2024gollie} evaluates 13 NER datasets in a zero-shot setting: FabNER \citep{kumar2022fabner},
MultiNERD \citep{tedeschi2022multinerd}, Broad Twitter \citep{derczynski2016broad}, HarveyNER \citep{chen2022harveyner},
E3C \citep{magnini2021e3c}, WikiEvents \citep{li2021wikievents}, five CrossNER domains \citep{liu2021crossner}, and MIT
Movie and Restaurant \citep{liu2013asgard}. We convert GoLLIE's own guideline text, along with five of its examples for
each type, into rulebooks without adding anything: the class name becomes the type, the first sentence of the
guideline becomes the description, and the remaining sentences and the examples become rule lines. Loading and scoring
are done with GoLLIE's code (commit \texttt{164c6117}). Since a rulebook lists its types in some order, we report the
mean over three orders (seeds 0, 24 and 42); the standard deviation is at most 2.4 F1 (Broad Twitter) and less than 1
for 10 of the 13 sets. This spread captures only the sensitivity to type order, and not the variation across training
runs or data samples.

\begin{table}[!htbp]
\centering\small
\begin{tabular}{@{}lrrrr@{}}
\toprule
Dataset & \rdn{} 0.8B & GoLLIE 7B & GoLLIE 13B & GoLLIE 34B \\
\midrule
FabNER & \best{32.7} & 24.8 & 25.4 & 26.3 \\
MultiNERD & \best{82.0} & 76.0 & 77.5 & 77.2 \\
Broad Twitter & 45.5 & 49.5 & \best{51.4} & 50.3 \\
HarveyNER & 33.5 & 37.3 & \best{41.3} & 38.9 \\
E3C & 47.7 & 59.0 & 59.0 & \best{60.0} \\
WikiEvents & 46.4 & 80.7 & 80.2 & \best{81.3} \\
CrossNER AI\dev & \best{66.7} & 59.1 & 56.7 & 61.6 \\
CrossNER Literature\dev & \best{70.1} & 62.7 & 59.7 & 59.1 \\
CrossNER Music\dev & \best{73.7} & 67.8 & 65.5 & 68.4 \\
CrossNER Politics\dev & \best{78.0} & 57.2 & 54.4 & 60.2 \\
CrossNER Science\dev & \best{66.0} & 55.5 & 56.2 & 56.3 \\
MIT Movie\dev & \best{71.3} & 63.0 & 62.5 & 62.4 \\
MIT Restaurant\dev & \best{63.8} & 43.4 & 49.8 & 52.7 \\
\midrule
Mean, 13 sets & \best{59.8} & 56.6 & 56.9 & 58.1 \\
Mean, 7 sets used in development\dev & \best{69.9} & 58.4 & 57.8 & 60.1 \\
Mean, 6 other sets & 48.0 & 54.6 & \best{55.8} & 55.7 \\
\bottomrule
\end{tabular}
\caption{Entity F1 with GoLLIE's guidelines, using GoLLIE's scorer. \rdn: mean over three type orders; GoLLIE: from
its paper. Means are unweighted over datasets. \dev Used in release selection (Table~\ref{tab:exposure}).}
\label{tab:gollie}
\end{table}

Over the 13 sets, \rdn{} gets a mean of 59.8 F1 as against 58.1 for GoLLIE 34B, with about 1/40 of its parameters,
and it is better on 9 sets (Table~\ref{tab:gollie}). This lead comes from the seven CrossNER and MIT sets, which were
used in development (69.9 vs.\ 60.1). On the remaining six sets, which were run only after the checkpoint was fixed,
\rdn{} averages 48.0 as against 55.7 and is better only on FabNER and MultiNERD. The largest drop is on WikiEvents,
which labels pronouns and common nouns (``his'', ``officials'', ``bomb'') as per the ACE05 scheme on which GoLLIE was
trained, whereas \rdn{} mostly labels names. On E3C, HarveyNER and Broad Twitter, its precision is low. GoLLIE's
numbers are zero-shot under its own protocol; because of the development use described above, and since our training
corpus cannot be inspected by readers, we do not make the same claim for \rdn.

\paragraph{Other generative extraction models.} SLIMER, KnowCoder and B2NER report results on the same seven CrossNER
and MIT sets, each with its own prompt and scorer (Table~\ref{tab:instruct}). The information they get for each type
is different: SLIMER gets a definition and guidelines, KnowCoder a class docstring with examples, and B2NER only the
label name. On the mean, \rdn{} is 15.9 points above SLIMER 7B and 9.8 points above KnowCoder 7B, on par with B2NER 7B,
and 2.2 points below B2NER 20B.

\begin{table}[!htbp]
\centering\small
\begin{tabular}{@{}lrrrrr@{}}
\toprule
Dataset & \rdn{} 0.8B & SLIMER 7B & KnowCoder 7B & B2NER 7B & B2NER 20B \\
\midrule
CrossNER AI & \best{66.7} & 50.1 & 60.3 & 64.1 & 64.7 \\
CrossNER Literature & 70.1 & 58.7 & 61.1 & 69.0 & \best{71.6} \\
CrossNER Music & 73.7 & 60.0 & 70.0 & 76.4 & \best{82.4} \\
CrossNER Politics & 78.0 & 63.9 & 72.2 & 75.5 & \best{78.2} \\
CrossNER Science & 66.0 & 56.3 & 59.1 & 76.7 & \best{79.4} \\
MIT Movie & 71.3 & 50.9 & 50.0 & 70.2 & \best{71.4} \\
MIT Restaurant & \best{63.8} & 38.2 & 48.2 & 56.8 & 57.1 \\
\midrule
Mean & 69.9 & 54.0 & 60.1 & 69.8 & \best{72.1} \\
\bottomrule
\end{tabular}
\caption{Entity F1 on the seven CrossNER and MIT sets, all of which were used in release selection. \rdn: the runs of
Table~\ref{tab:gollie}. Baselines from SLIMER \citep[Table 3]{zamai2024slimer}, KnowCoder \citep[Table 2, without
refinement on human-annotated data]{li2024knowcoder} and B2NER \citep[Table 3]{yang2025b2ner}.}
\label{tab:instruct}
\end{table}

\subsection{The same weights with revised rules}

In this section only the rulebook is changed. The added rules are fitted on the dev data of each dataset, so this is
a development-informed adaptation of the rulebook. Starting from each GoLLIE rulebook above, we add rule lines which a
language model proposed from the dev-set errors, without changing the label names, label sets or descriptions. Each
dataset had 2 to 7 rule versions, and the version with the best dev score was kept. For the CrossNER, MIT, FabNER and
MultiNERD sets only the kept version was run on test, whereas for Broad Twitter, HarveyNER, E3C and WikiEvents one
earlier version each was also run on test. E3C does not have a public dev split, so its train split was used as dev,
and for MIT 500 rows of the train split were used as dev. Since the added lines also contain domain knowledge and
examples, the gains reflect both instruction following and added information; also, the baselines were not given
revised guidelines.

\begin{table}[!htbp]
\centering\small
\begin{tabular}{@{}lrrrrr@{}}
\toprule
Dataset & GoLLIE guidelines & Revised rules & Gain & Lines added & Best GoLLIE \\
\midrule
FabNER & 32.7 & \best{35.4} & +2.7 & 24 & 26.3 \\
MultiNERD & 82.0 & \best{87.6} & +5.6 & 15 & 77.5 \\
Broad Twitter & 45.5 & \best{70.6} & +25.1 & 7 & 51.4 \\
HarveyNER & 33.5 & \best{48.1} & +14.6 & 11 & 41.3 \\
E3C & 47.7 & 59.4 & +11.7 & 7 & \best{60.0} \\
WikiEvents & 46.4 & 53.6 & +7.2 & 22 & \best{81.3} \\
CrossNER AI\dev & 66.7 & \best{74.4} & +7.7 & 22 & 61.6 \\
CrossNER Literature\dev & 70.1 & \best{71.5} & +1.4 & 10 & 62.7 \\
CrossNER Music\dev & 73.7 & \best{79.5} & +5.8 & 13 & 68.4 \\
CrossNER Politics\dev & 78.0 & \best{80.7} & +2.7 & 7 & 60.2 \\
CrossNER Science\dev & 66.0 & \best{75.4} & +9.4 & 9 & 56.3 \\
MIT Movie\dev & 71.3 & \best{78.5} & +7.2 & 15 & 63.0 \\
MIT Restaurant\dev & 63.8 & \best{68.1} & +4.3 & 11 & 52.7 \\
\midrule
Mean, 13 sets & 59.8 & \best{67.9} & +8.1 & & 58.7 \\
Mean, 7 development sets\dev & 69.9 & \best{75.4} & +5.5 & & 60.7 \\
Mean, 6 other sets & 48.0 & \best{59.1} & +11.1 & & 56.3 \\
\bottomrule
\end{tabular}
\caption{Entity F1 with rule lines added to GoLLIE's guidelines, weights unchanged, using GoLLIE's scorer. ``Best
GoLLIE'' is the best of the three GoLLIE sizes on each row, with its own guidelines; its mean is the mean of these
per-row bests. This is development-informed and not an equal-information comparison. \dev Used in release selection
(Table~\ref{tab:exposure}).}
\label{tab:tuned}
\end{table}

The revised rules improve all 13 test scores, by 8.1 F1 on the mean (Table~\ref{tab:tuned}). On the seven sets used
in development the mean goes up from 69.9 to 75.4 (best GoLLIE: 60.7), and on the other six from 48.0 to 59.1 (best
GoLLIE: 56.3); on these six, \rdn{} is ahead on FabNER, MultiNERD, Broad Twitter and HarveyNER, and behind on E3C and
WikiEvents. Each kept rulebook adds 7 to 24 lines (median 11) to GoLLIE's guidelines, written in at most three rounds
(five for E3C). We also observe that the gains shrink from dev to test after several rounds: CrossNER AI gained 12.8
on dev but only 7.7 on test.

\paragraph{BUSTER.} BUSTER \citep{zugarini2023buster} labels six transaction roles in M\&A documents (buyer, acquired
company, seller, legal and generic advisors, and annual revenues). We follow the protocol of SLIMER (fold 5 as test,
fold 1 as dev, 900-character windows, UniNER's evaluator), except that windows longer than 256 tokens are split into
pieces of at most 250 tokens. \rdn{} gets 22.1 micro-F1 with SLIMER's definitions and guidelines as the rulebook, and
35.8 with rules rewritten on fold 1, as against 45.3 reported for SLIMER 7B, 34.8 for UniNER-7B-type and 27.7 for
GoLLIE \citep[Table 5]{zamai2024slimer}. Seven rewrites were scored on fold 5 in addition to fold 1. Out of the five
that keep the six BUSTER types (fold 5: 30.2 to 35.8), we kept the one with the best fold-1 score. With SLIMER's
wording, the model labels every amount as revenue and assigns a role to most companies. The other two rewrites add
helper types for other companies and other amounts, whose spans are removed before scoring. These reached 47.9 on
fold 1 and 47.1 on fold 5; however, since they change the label set, we do not report them as BUSTER results. They do
suggest that a part of the failure is about abstention: the same rules worked better as an alternative type than as
an instruction to leave the span unlabelled.

\subsection{Open NER with type descriptions or type names}
\label{sec:opener}

For comparison with open-type encoders, we run the seven CrossNER and MIT test sets (6,470 sentences) with each type
given either as a one-line description or only by its name (Table~\ref{tab:opener}). For our runs of the other
models, the first number is with the default threshold of the model and the second with a threshold chosen on the dev
sets; \rdn{} keeps its fixed setting, with a 160-token query window in which every query fits. GLiNER and NuNER were run
using the \texttt{gliner} library, and the labels for NuNER were lower-cased, as required by its model card. NuNER
Zero's own reported score of 68.0 on these sets is a token-level F1; when scored in the same way, our run gives 67.9.
The Policy-Linter \citep{liquid2026policylinter} was given the same descriptions and rule lines, one rule per type,
with the phrasing and threshold chosen on dev.

\begin{table}[!htbp]
\centering\small
\begin{tabular}{@{}lcc@{}}
\toprule
Model & With descriptions & Names only \\
\midrule
\rdn{} 0.8B & \best{63.1} & 56.2 \\
GLiNER large v2.5, our run & 61.7 / 62.2 & 61.6 / 63.1 \\
GLiNER2.5 base, our run & 58.5 / -- & 55.5 / -- \\
NuNER Zero-span 0.4B, our run & 26.5 / 55.5 & 62.6 / 62.6 \\
NuNER Zero 0.4B, our run & 25.8 / 46.6 & 56.8 / 56.9 \\
Policy-Linter 350M, our run & 47.5 / 48.5 & -- \\
GNER-T5-large 0.78B \citep{ding2024gner} & -- & \best{63.5} \\
UniNER-7B-definition \citep{zhou2024universalner} & 45.0 & -- \\
UniNER-7B-type \citep{zhou2024universalner} & -- & 53.4 \\
InstructUIE 11B \citep{wang2023instructuie} & -- & 47.3 \\
\bottomrule
\end{tabular}
\caption{Mean entity F1 on the seven CrossNER and MIT test sets (used in release selection), exact offsets and type.
Our runs: default threshold / dev-tuned threshold. UniNER-7B-definition as reported by SLIMER \citep[Table
3]{zamai2024slimer}. GNER and UniNER-7B-type follow UniNER's setup, which drops the ``misc'' type of CrossNER; the
other rows keep it.}
\label{tab:opener}
\end{table}

With descriptions, the 63.1 of \rdn{} is the highest score in Table~\ref{tab:opener}, 0.9 above GLiNER large with a
dev-tuned threshold; since each configuration was run only once, this margin is only descriptive. With names only,
\rdn{} is 5.4 points behind GLiNER large at its default threshold, 6.4 behind NuNER Zero-span and 7.3 behind
GNER-T5-large, which is a generative model of similar size. Descriptions reduce the scores of both NuNER models, which
were trained on short type names. The Policy-Linter scores each word separately, so multi-word names often get broken.

\subsection{Span labelling on S1MB}
\label{sec:s1mb}

S1MB \citep{s1mb} gives a text, a span and a list of candidate types, and the task is to choose the type. In its two
entity-labelling tasks the candidates do not come with definitions: in the 358 Few-NERD \citep{ding2021fewnerd} cases
(100 sentences, 8 candidate types each) every description just repeats the type name, and in the 353 Gretel PII cases
(100 documents, 36 candidate types each) it is the type name with the underscores replaced by spaces. Each case is
converted into a rulebook with one \texttt{[TYPE]} section per candidate, its S1MB description as the
\texttt{[DESCRIPTION]} and the standard one-line \texttt{[RULES]} header, and the span is labelled in label mode
without allowing $\none$ (Table~\ref{tab:s1mb}). On the mean of the two tasks, \rdn{} would be ranked 87th of 208 (the
207 leaderboard entries plus \rdn) and 3rd of the 60 entries with a reported size of 1B or less. This rank covers only
these two out of the 137 tasks of S1MB, and the entries differ in how much they were exposed to the data of these
tasks. \rdn{} was partly trained on texts and annotations from the Few-NERD training split, so its Few-NERD score is
not a zero-shot transfer result.

\begin{table}[!htbp]
\centering\small
\begin{tabular}{@{}lrrrr@{}}
\toprule
Model & Params & Few-NERD & Gretel PII & Mean \\
\midrule
bekko-system-one-v0-400m$^\dagger$ & 0.39B & \best{89.4} & 95.2 & \best{92.3} \\
Superion S1 & n/a & 88.5 & \best{95.5} & 92.0 \\
Jev 1.13.0 & n/a & 80.2 & 88.1 & 84.1 \\
Fastino GLiDE (hosted API) & n/a & 83.2 & 74.2 & 78.7 \\
Liquid AI d1-2B, our run & 1.92B & 70.1 & 78.5 & 74.3 \\
\rdn$^\ddagger$ & 0.8B & 71.8 & 72.2 & 72.0 \\
bekko-system-one-v0-17m$^\dagger$ & 0.02B & 76.0 & 66.9 & 71.4 \\
Mapika/decider-0.8b & 0.75B & 59.5 & 68.6 & 64.0 \\
GLiNER2.5-Decide & 0.49B & 49.7 & 27.2 & 38.5 \\
Liquid AI d1-omni-600M, our run & 0.6B & 31.8 & 30.6 & 31.2 \\
\bottomrule
\end{tabular}
\caption{Accuracy on the two entity-labelling tasks of S1MB (selected rows). Baseline rows not marked ``our run'' are
taken from the S1MB leaderboard. $^\dagger$Training data includes the Few-NERD and Gretel PII training splits.
$^\ddagger$Training includes Few-NERD training-split examples; both task scores were used in release selection.}
\label{tab:s1mb}
\end{table}

\subsection{Against frontier LLMs}
\label{sec:frontier}

We gave five frontier models the same rulebook text which \rdn{} gets, along with the sentence (or the span to be
labelled) and a JSON output format, on two sets: the 431 CrossNER AI test sentences (extraction, with GoLLIE's
guidelines and the types in seed-0 order, for which \rdn{} gets 68.1 instead of the three-order mean of 66.7) and the
358 S1MB Few-NERD spans (labelling). Both these sets were used in the release selection of \rdn{}
(Table~\ref{tab:exposure}), and hence this comparison is not an independent test of generalisation. Claude Opus 5.5
(\texttt{claude-opus-5-5}) and Claude Haiku 5.5 (\texttt{claude-haiku-5-5}) were run through their provider's API with
the default settings (adaptive thinking, effort medium), with structured outputs restricting the JSON to the types of
the rulebook. GPT-5.4 (\texttt{gpt-5.4}, reasoning effort medium), Gemini 3.1 Pro (\texttt{gemini-3.1-pro}, thinking
level high) and Claude Opus 4.8 (\texttt{claude-opus-4.8}, effort high) were run through a third-party API gateway
which does not enforce a schema, so the JSON shape and the allowed types were given in the prompt; web search was
disabled. Each model was run once, on 1 November 2026, with 8 requests in flight. The frontier models return the span
text, which we map to its next occurrence in the sentence. All the answers could be parsed, and the only returned span
that could not be found in its sentence (from Claude Haiku 5.5) is counted as a false positive.

\begin{table}[!htbp]
\centering\small\setlength{\tabcolsep}{3.5pt}
\begin{tabular}{@{}lrrrrr@{}}
\toprule
& \multicolumn{2}{c}{Quality} & \multicolumn{2}{c}{Est.\ \$ per 1,000 requests} & \\
\cmidrule(lr){2-3}\cmidrule(lr){4-5}
Model & CrossNER AI F1 & Few-NERD acc. & cached & new rulebook & Seconds \\
\midrule
Claude Opus 5.5 & \best{79.4} & \best{87.2} & 2.42 & 10.02 & 2.2 \\
Claude Opus 4.8 & 77.1 & 84.4 & 2.92 & 10.65 & 4.2 \\
GPT-5.4 & 73.5 & 81.3 & 5.32 & 9.41 & 8.6 \\
Claude Haiku 5.5 & 73.1 & 81.8 & 0.19 & 0.37 & 2.3 \\
Gemini 3.1 Pro & 72.4 & 81.6 & 17.27 & 20.90 & 16.8 \\
\midrule
\rdn, RTX A5000 GPU & 68.1 & 71.8 & \best{0.0022} & \best{0.017} & \best{0.05} / \best{0.39} \\
\rdn, 2-vCPU server & 68.1 & 71.8 & 0.022 & 0.27 & 1.3 / 16.3 \\
\bottomrule
\end{tabular}
\caption{The same rulebooks given to frontier LLMs. One request is a CrossNER AI extraction, standardised to a
2,000-token prompt (the measured prompts were about 1,200 to 2,300 tokens, depending on the tokeniser and the output
schema). Estimated frontier cost: 2,000 input tokens plus the mean measured output tokens of the model, at the
per-token prices charged on 1 November 2026 (the provider's API prices for the two Claude 5.5 models and the gateway's
prices for the other three, which may differ from the providers' list prices); ``cached'' bills the full prompt at the
cache-read price, taken as 10\% of the input price where it is not listed. Estimated \rdn{} cost: seconds per request
multiplied by the hourly rental price (\$0.16 for the GPU, \$0.0586 for the 2-vCPU server), assuming a fully used
machine. Seconds: frontier, mean API wall time per request; \rdn, rulebook cached / new rulebook.}
\label{tab:frontier}
\end{table}

\rdn{} is behind by 4.3 to 11.3 F1 on extraction and by 9.5 to 15.4 points on labelling (Table~\ref{tab:frontier}).
Its estimated cost is lower under the assumptions stated above: with the rulebook cached on both sides, it is about 85
times lower than that of Claude Haiku 5.5, the cheapest frontier model here, on a rented RTX A5000, and about 9 times
lower on a 2-vCPU server without a GPU. When every request comes with a new rulebook, the CPU advantage over Haiku
comes down to 1.4 times, since reading the CrossNER AI rulebook (1,074 tokens in the tokeniser of \rdn) takes about 15
seconds on that server.

It should be noted that these are estimates and not actual bills. The cached column bills the per-request text at the
cache-read price and does not include cache writes; billing the roughly 64 uncached tokens per request of the Claude
runs at the full input price, and adding one cache write for every 1,000 requests, increases the frontier cached costs
by 1 to 11\%. The \rdn{} figures assume a machine which is kept fully busy, and they scale inversely with its
utilisation: with the rulebook cached, the GPU stays below the estimated cost of Haiku down to about 1\% utilisation
and the 2-vCPU server down to about 12\%; with a new rulebook for every request, these thresholds are about 5\% and
73\%. The frontier timings are wall times measured with 8 requests in flight and are taken as single-request latency.
The GPU timings of \rdn{} come from a separate measurement with a 2,000-token rulebook on an NVIDIA A10, repeated on an
RTX A5000 with the same result, and not from these two sets. Its CPU timings were measured one request at a time on a
2-vCPU cloud server (one physical core, one PyTorch thread) with the CrossNER AI rulebook: the mean of 20 requests with
the rulebook cached, and of 10 requests with the cache cleared before each one.

\paragraph{Speed.} When a rulebook is already loaded, extraction takes 0.4 to 0.7 seconds per sentence on a 4-core CPU
or an Apple M2, and 0.05 seconds per text on an NVIDIA A10 or RTX A5000. On the M2, the first text after loading or
editing a 4,300-character rulebook of 14 types takes about 3.5 seconds, and 16 texts in one call take about 6.8
seconds.

\section{Which rules work}
\label{sec:analysis}

Table~\ref{tab:edits} shows single edits on short texts, all with the released model and without any retraining. We
wrote these examples, and also the travel-desk rulebook below, to illustrate each kind of edit; so they show what the
model is capable of, and not how reliably it follows unfamiliar rules. On a travel-desk rulebook with 11 types (general
rules, six precedence rules, numbered type rules with examples, and exclusions), the full rulebook got 19 of the 21
test queries exactly right, as compared to 11 with types and descriptions only and 9 with type names only. Both the
errors came from one rule: when a single code was given the wrong name (``my ticket number is ZK48TQ''), it kept the
type of that name, while the format rule worked when both kinds of code were present together.

\begin{table}[!htbp]
\centering\small
\begin{tabularx}{\linewidth}{@{}l>{\raggedright\arraybackslash}Xll@{}}
\toprule
Edit & Rule line added & Before & After \\
\midrule
Boundary & \texttt{PR1 A price limit keeps its limit word in the span: "under \$50", ...} & \$120 & under \$120 \\
Exclusion & \texttt{NE1 Our own company and products: "Acme", "Acme Home". Never label them.} & Acme, Acme Home & (removed) \\
Boundary & \texttt{PE1 Label the full name; leave out titles such as "Dr" or "Prof".} & Prof Ada Lovelace & Ada Lovelace \\
Override & \texttt{The format decides ...: a reference starting with \# is ORDER\_ID ...; starting with INV- is INVOICE\_ID ...} & INV-7731 \textsc{order} & INV-7731 \textsc{invoice} \\
Coverage & \texttt{PE1 Also label the pronouns that refer to a person: "she", "he", ...} & Maria & Maria, She, her, her \\
Split type & \texttt{[TYPE] LANGUAGE} + \texttt{LA1 Programming languages are LANGUAGE, never SKILL.} & Python \textsc{skill} & Python \textsc{language} \\
New type & \texttt{[TYPE] TICKER} + one description line & -- & AAPL \textsc{ticker} \\
\bottomrule
\end{tabularx}
\caption{Single rulebook edits and their effect on the output of the released model, chosen by us as illustrations and
not sampled. Some quoted rule examples (``under \$50'', ``\#B-11872'') are different from the extracted strings. The
outputs agree with those rules, but these selected examples do not establish that rules are followed reliably in
general. The full rulebooks and texts are given on the model card.}
\label{tab:edits}
\end{table}

While writing the revised rulebooks of Table~\ref{tab:tuned}, we also observed the following patterns (counts are on
dev):
\begin{itemize}
  \setlength\itemsep{1pt}
  \item \textbf{Boundary rules and exclusions of common false positives worked.} On Broad Twitter, a rule that the
    span should include the ``@'' increased @-mention recall from 17\% to 61\%. On HarveyNER, a rule never to label
    ``Houston'', ``Texas'' or ``Harvey'' reduced those predictions from 389 to 5.
  \item \textbf{Rules separating two confusable types gave the largest gains.} ``Scientist, not Person'' reduced the
    scientist spans labelled as Person on CrossNER Science from 212 to 23; similar rules worked for MusicalArtist vs.\
    Person (100 to 25) and PoliticalParty vs.\ Organization (76 to 19).
  \item \textbf{A quoted example was counted as a positive for the type under which it is listed, even inside a
    negative sentence.} On MultiNERD, a rule under the Time type which said that years are never Time, quoting
    ``2014'', increased the years labelled Time from 2,630 to 4,331. Moving the same exclusion to the general rules
    reduced the Time false positives from 2,268 to 443.
  \item \textbf{Pronouns quoted in a short list were followed, but common nouns mostly were not.} On WikiEvents,
    quoting ``his'' and ``their'' increased them from 6 and 1 correct to 24 each, whereas group nouns such as
    ``authorities'' or ``forces'' were almost never labelled, even when quoted.
  \item \textbf{Rules that go against familiar entity-type associations often failed.} On BUSTER, rules restricting
    revenue to revenue amounts only, and not every amount, left the revenue precision at about 9\%, whereas the same
    content worked better as a helper type. One possible explanation is that the model falls back on what an amount
    usually is, but our tests do not isolate the cause. The results were also sensitive to wording: 22.1 to 35.8 with
    the same weights.
\end{itemize}

\section{Limitations}

Rules that go against familiar entity-type associations often failed in our experiments: relabelling a person's name
as something else, asking for common nouns as entities, or keeping only some of the amounts of one kind. Rules that
require counting, or judging what did not happen (``only cities the writer visited, not ones they plan to visit''),
were not followed. Rulebooks with only type names are weaker than descriptive rulebooks. When the condition for a type
is not clearly met, the model tends to assign a label instead of abstaining. Spans are limited to 16 tokens, and long
texts are read in 256-token windows, so the same name can get different labels in different parts of a document.
Rulebooks were tested up to about 10,000 tokens. The model has been evaluated only on English benchmarks.

There are also limits on the evidence. Seven of the 13 GoLLIE sets and both S1MB tasks were used in release selection,
and both frontier-comparison sets belong to these groups. We have not evaluated the frozen model, together with a
frozen rule-writing procedure, on new test data which was not used in development. The training data includes
Few-NERD training-split examples, and the constructed corpus is not available for an independent overlap audit.
These conditions limit any claims about generalisation. The rule-following evidence in Section~\ref{sec:analysis} is
illustrative: we have not run a frozen set of counterfactual rulebook pairs, an ablation without the repeated text, or
a check that cached and uncached encodings give the same outputs. Each configuration was run once, so small margins,
such as 63.1 vs.\ 62.2 in Table~\ref{tab:opener}, should not be taken as evidence of a real difference.

\paragraph{Intended use.} \rdn{} is meant for extracting entities from English text when the user needs control over
what counts as an entity. Its outputs and confidences are model scores and not guarantees: they should be verified
before taking decisions in legal, medical or financial work, and the model should not be the only safeguard when
finding personal data for redaction.

\section{Conclusion}

\rdn{} combines a cached plain-English rulebook with non-generative span scoring in a 0.8B model which can be run
locally. The evaluation shows useful boundary and type changes through rulebook edits, along with failures on some
exclusions and on rules that go against familiar entity-type associations. The mean F1 of 59.8 across GoLLIE's 13
datasets is higher than the published GoLLIE 34B mean of 58.1, but this mean includes seven sets used in release
selection; on the remaining six sets the comparison is reversed, 48.0 vs.\ 55.7. Rulebooks revised on development
data raise the 13-set mean to 67.9 with the same weights. On the two frontier-comparison sets, \rdn{} is 4.3 to 11.3
F1 behind on extraction and 9.5 to 15.4 accuracy points behind on labelling, at a lower estimated cost under the stated
utilisation and caching assumptions. These results support a deployable extraction system and a description of its
observed behaviour; stronger claims on rule following will need independent data and controlled ablations.

\paragraph{Result verification.} The per-dataset scores and means of Tables~\ref{tab:gollie} and~\ref{tab:tuned} and
the frontier scores of Table~\ref{tab:frontier} were recomputed from the saved predictions.

\paragraph{Use of AI tools.} The authors conceived the method, designed the rulebook format, the training data and
the experiments, and made the modelling and evaluation decisions. AI coding assistants implemented the training and
evaluation code under the direction of the authors, and an AI writing assistant helped in drafting the text from the
authors' results. Language models also generated parts of the training rulebooks, audited labels
(Section~\ref{sec:model}), and proposed candidate rule lines for Table~\ref{tab:tuned} from dev-set errors, which were
kept by dev score. The authors have reviewed all the content and take responsibility for it.

{\sloppy\paragraph{Availability.} Weights (Apache-2.0, a modified Qwen3.5-0.8B): \url{https://huggingface.co/jungroo-ai/redefiner-0.8b};
the file \texttt{model.safetensors} has SHA-256\\
{\footnotesize\texttt{8650567b860d59f01b1b930097a176cd4c99764e34e9d89446425d08954cf111}}.
Code, rulebooks and reproduction scripts: \url{https://github.com/jungroo-ai/redefiner}, release v1.0.7. Every rulebook
reported here is in the \texttt{benchmarks/rulebooks/} folder of the repository, and \texttt{benchmarks/reproduce/}
reruns CrossNER AI and S1MB Few-NERD and compares every prediction with the runs reported here.\par}

\bibliographystyle{plainnat}
\bibliography{references}

\begin{thebibliography}{29}
\providecommand{\natexlab}[1]{#1}
\providecommand{\url}[1]{\texttt{#1}}
\expandafter\ifx\csname urlstyle\endcsname\relax
  \providecommand{\doi}[1]{doi: #1}\else
  \providecommand{\doi}{doi: \begingroup \urlstyle{rm}\Url}\fi

\bibitem[BehnamGhader et~al.(2024)BehnamGhader, Adlakha, Mosbach, Bahdanau,
  Chapados, and Reddy]{behnamghader2024llm2vec}
Parishad BehnamGhader, Vaibhav Adlakha, Marius Mosbach, Dzmitry Bahdanau,
  Nicolas Chapados, and Siva Reddy.
\newblock {LLM2Vec}: Large language models are secretly powerful text encoders.
\newblock In \emph{First Conference on Language Modeling (COLM)}, 2024.
\newblock URL \url{https://openreview.net/forum?id=IW1PR7vEBf}.

\bibitem[Bogdanov et~al.(2024)Bogdanov, Constantin, Bernard, Crabb{\'e}, and
  Bernard]{bogdanov2024nuner}
Sergei Bogdanov, Alexandre Constantin, Timoth{\'e}e Bernard, Benoit Crabb{\'e},
  and Etienne Bernard.
\newblock {NuNER}: Entity recognition encoder pre-training via {LLM}-annotated
  data.
\newblock In \emph{Proceedings of the 2024 Conference on Empirical Methods in
  Natural Language Processing (EMNLP)}, 2024.
\newblock URL \url{https://aclanthology.org/2024.emnlp-main.660/}.

\bibitem[Chen et~al.(2022)Chen, Xu, Zhang, and Huang]{chen2022harveyner}
Pei Chen, Haotian Xu, Cheng Zhang, and Ruihong Huang.
\newblock Crossroads, buildings and neighborhoods: A dataset for fine-grained
  location recognition.
\newblock In \emph{Proceedings of the 2022 Conference of the North American
  Chapter of the Association for Computational Linguistics (NAACL)}, 2022.
\newblock URL \url{https://aclanthology.org/2022.naacl-main.243/}.

\bibitem[Derczynski et~al.(2016)Derczynski, Bontcheva, and
  Roberts]{derczynski2016broad}
Leon Derczynski, Kalina Bontcheva, and Ian Roberts.
\newblock Broad {Twitter} corpus: A diverse named entity recognition resource.
\newblock In \emph{Proceedings of the 26th International Conference on
  Computational Linguistics (COLING)}, 2016.
\newblock URL \url{https://aclanthology.org/C16-1111/}.

\bibitem[Ding et~al.(2021)Ding, Xu, Chen, Wang, Han, Xie, Zheng, and
  Liu]{ding2021fewnerd}
Ning Ding, Guangwei Xu, Yulin Chen, Xiaobin Wang, Xu~Han, Pengjun Xie, Hai-Tao
  Zheng, and Zhiyuan Liu.
\newblock {Few-NERD}: A few-shot named entity recognition dataset.
\newblock In \emph{Proceedings of the 59th Annual Meeting of the Association
  for Computational Linguistics (ACL)}, 2021.
\newblock URL \url{https://aclanthology.org/2021.acl-long.248/}.

\bibitem[Ding et~al.(2024)Ding, Li, Wang, Tang, Yan, and Zhang]{ding2024gner}
Yuyang Ding, Juntao Li, Pinzheng Wang, Zecheng Tang, Bowen Yan, and Min Zhang.
\newblock Rethinking negative instances for generative named entity
  recognition.
\newblock In \emph{Findings of the Association for Computational Linguistics:
  ACL 2024}, 2024.
\newblock URL \url{https://aclanthology.org/2024.findings-acl.206/}.

\bibitem[FitzGerald et~al.(2022)FitzGerald, Hench, Peris, Mackie, Rottmann,
  Sanchez, Nash, Urbach, et~al.]{fitzgerald2022massive}
Jack FitzGerald, Christopher Hench, Charith Peris, Scott Mackie, Kay Rottmann,
  Ana Sanchez, Aaron Nash, Liam Urbach, et~al.
\newblock {MASSIVE}: A 1m-example multilingual natural language understanding
  dataset with 51 typologically-diverse languages.
\newblock \emph{arXiv preprint arXiv:2204.08582}, 2022.
\newblock URL \url{https://arxiv.org/abs/2204.08582}.

\bibitem[Gim et~al.(2024)Gim, Chen, Lee, Sarda, Khandelwal, and
  Zhong]{gim2024promptcache}
In~Gim, Guojun Chen, Seung-seob Lee, Nikhil Sarda, Anurag Khandelwal, and Lin
  Zhong.
\newblock Prompt cache: Modular attention reuse for low-latency inference.
\newblock In \emph{Proceedings of Machine Learning and Systems (MLSys)}, 2024.
\newblock URL
  \url{https://proceedings.mlsys.org/paper_files/paper/2024/hash/a66caa1703fe34705a4368c3014c1966-Abstract-Conference.html}.

\bibitem[{hotchpotch}(2026)]{s1mb}
{hotchpotch}.
\newblock {S1MB-english-v1}.
\newblock \url{https://huggingface.co/datasets/hotchpotch/S1MB-english-v1},
  2026.
\newblock Leaderboard results:
  \url{https://huggingface.co/datasets/hotchpotch/s1mb-result}, revision
  5142118d, accessed October 2026.

\bibitem[Hu et~al.(2022)Hu, Shen, Wallis, Allen-Zhu, Li, Wang, Wang, and
  Chen]{hu2022lora}
Edward~J. Hu, Yelong Shen, Phillip Wallis, Zeyuan Allen-Zhu, Yuanzhi Li, Shean
  Wang, Lu~Wang, and Weizhu Chen.
\newblock {LoRA}: Low-rank adaptation of large language models.
\newblock In \emph{International Conference on Learning Representations
  (ICLR)}, 2022.
\newblock URL \url{https://openreview.net/forum?id=nZeVKeeFYf9}.

\bibitem[Kumar and Starly(2022)]{kumar2022fabner}
Aman Kumar and Binil Starly.
\newblock {FabNER}: Information extraction from manufacturing process science
  domain literature using named entity recognition.
\newblock \emph{Journal of Intelligent Manufacturing}, 33:\penalty0 2393--2407,
  2022.
\newblock URL \url{https://doi.org/10.1007/s10845-021-01807-x}.

\bibitem[Lee et~al.(2017)Lee, He, Lewis, and Zettlemoyer]{lee2017coref}
Kenton Lee, Luheng He, Mike Lewis, and Luke Zettlemoyer.
\newblock End-to-end neural coreference resolution.
\newblock In \emph{Proceedings of the 2017 Conference on Empirical Methods in
  Natural Language Processing (EMNLP)}, pages 188--197, 2017.
\newblock URL \url{https://aclanthology.org/D17-1018/}.

\bibitem[Li et~al.(2021)Li, Ji, and Han]{li2021wikievents}
Sha Li, Heng Ji, and Jiawei Han.
\newblock Document-level event argument extraction by conditional generation.
\newblock In \emph{Proceedings of the 2021 Conference of the North American
  Chapter of the Association for Computational Linguistics (NAACL)}, 2021.
\newblock URL \url{https://aclanthology.org/2021.naacl-main.69/}.

\bibitem[Li et~al.(2024)Li, Zeng, Zuo, Ren, Liu, Su, Guo, Liu,
  et~al.]{li2024knowcoder}
Zixuan Li, Yutao Zeng, Yuxin Zuo, Weicheng Ren, Wenxuan Liu, Miao Su, Yucan
  Guo, Yantao Liu, et~al.
\newblock {KnowCoder}: Coding structured knowledge into {LLMs} for universal
  information extraction.
\newblock In \emph{Proceedings of the 62nd Annual Meeting of the Association
  for Computational Linguistics (ACL)}, 2024.
\newblock URL \url{https://aclanthology.org/2024.acl-long.475/}.

\bibitem[{Liquid AI}(2026)]{liquid2026policylinter}
{Liquid AI}.
\newblock {LFM2.5-Encoder-350M-Policy-Linter}.
\newblock
  \url{https://huggingface.co/LiquidAI/LFM2.5-Encoder-350M-Policy-Linter},
  2026.
\newblock Accessed October 2026.

\bibitem[Liu et~al.(2013)Liu, Pasupat, Cyphers, and Glass]{liu2013asgard}
Jingjing Liu, Panupong Pasupat, Scott Cyphers, and Jim Glass.
\newblock Asgard: A portable architecture for multilingual dialogue systems.
\newblock In \emph{IEEE International Conference on Acoustics, Speech and
  Signal Processing (ICASSP)}, 2013.
\newblock URL
  \url{https://sls.csail.mit.edu/publications/2013/Liu_ICASSP-2013.pdf}.

\bibitem[Liu et~al.(2021)Liu, Xu, Yu, Dai, Ji, Cahyawijaya, Madotto, and
  Fung]{liu2021crossner}
Zihan Liu, Yan Xu, Tiezheng Yu, Wenliang Dai, Ziwei Ji, Samuel Cahyawijaya,
  Andrea Madotto, and Pascale Fung.
\newblock {CrossNER}: Evaluating cross-domain named entity recognition.
\newblock In \emph{Proceedings of the AAAI Conference on Artificial
  Intelligence}, 2021.
\newblock URL \url{https://ojs.aaai.org/index.php/AAAI/article/view/17587}.

\bibitem[Magnini et~al.(2021)Magnini, Altuna, Lavelli, Speranza, and
  Zanoli]{magnini2021e3c}
Bernardo Magnini, Bego{\~n}a Altuna, Alberto Lavelli, Manuela Speranza, and
  Roberto Zanoli.
\newblock The {E3C} project: European clinical case corpus.
\newblock In \emph{Proceedings of the Annual Conference of the Spanish
  Association for Natural Language Processing: Projects and Demonstrations
  (SEPLN-PD)}, 2021.
\newblock URL \url{https://ceur-ws.org/Vol-2968/}.

\bibitem[{Qwen Team}(2026)]{qwen35}
{Qwen Team}.
\newblock {Qwen3.5-0.8B}.
\newblock \url{https://huggingface.co/Qwen/Qwen3.5-0.8B}, 2026.

\bibitem[Sainz et~al.(2024)Sainz, Garc{\'i}a-Ferrero, Agerri, Lopez~de Lacalle,
  Rigau, and Agirre]{sainz2024gollie}
Oscar Sainz, Iker Garc{\'i}a-Ferrero, Rodrigo Agerri, Oier Lopez~de Lacalle,
  German Rigau, and Eneko Agirre.
\newblock {GoLLIE}: Annotation guidelines improve zero-shot
  information-extraction.
\newblock In \emph{The Twelfth International Conference on Learning
  Representations (ICLR)}, 2024.
\newblock URL \url{https://arxiv.org/abs/2310.03668v3}.

\bibitem[Springer et~al.(2025)Springer, Kotha, Fried, Neubig, and
  Raghunathan]{springer2025repetition}
Jacob~Mitchell Springer, Suhas Kotha, Daniel Fried, Graham Neubig, and Aditi
  Raghunathan.
\newblock Repetition improves language model embeddings.
\newblock In \emph{The Thirteenth International Conference on Learning
  Representations (ICLR)}, 2025.
\newblock URL \url{https://arxiv.org/abs/2402.15449}.

\bibitem[Tedeschi and Navigli(2022)]{tedeschi2022multinerd}
Simone Tedeschi and Roberto Navigli.
\newblock {MultiNERD}: A multilingual, multi-genre and fine-grained dataset for
  named entity recognition (and disambiguation).
\newblock In \emph{Findings of the Association for Computational Linguistics:
  NAACL 2022}, 2022.
\newblock URL \url{https://aclanthology.org/2022.findings-naacl.60/}.

\bibitem[Wang et~al.(2023)Wang, Zhou, Zu, Xia, Chen, Zhang,
  et~al.]{wang2023instructuie}
Xiao Wang, Weikang Zhou, Can Zu, Han Xia, Tianze Chen, Yuansen Zhang, et~al.
\newblock {InstructUIE}: Multi-task instruction tuning for unified information
  extraction.
\newblock \emph{arXiv preprint arXiv:2304.08085}, 2023.
\newblock URL \url{https://arxiv.org/abs/2304.08085}.

\bibitem[Yang et~al.(2025{\natexlab{a}})Yang, Kautz, and
  Hatamizadeh]{yang2025gateddeltanet}
Songlin Yang, Jan Kautz, and Ali Hatamizadeh.
\newblock Gated delta networks: Improving {Mamba2} with delta rule.
\newblock In \emph{The Thirteenth International Conference on Learning
  Representations (ICLR)}, 2025{\natexlab{a}}.
\newblock URL
  \url{https://research.nvidia.com/publication/2025-04_gated-delta-networks-improving-mamba2-delta-rule}.

\bibitem[Yang et~al.(2025{\natexlab{b}})Yang, Zhao, Huang, Ye, Wang, Zheng,
  et~al.]{yang2025b2ner}
Yuming Yang, Wantong Zhao, Caishuang Huang, Junjie Ye, Xiao Wang, Huiyuan
  Zheng, et~al.
\newblock Beyond boundaries: Learning a universal entity taxonomy across
  datasets and languages for open named entity recognition.
\newblock In \emph{Proceedings of the 31st International Conference on
  Computational Linguistics (COLING)}, 2025{\natexlab{b}}.
\newblock URL \url{https://aclanthology.org/2025.coling-main.725/}.

\bibitem[Zamai et~al.(2024)Zamai, Zugarini, Rigutini, Ernandes, and
  Maggini]{zamai2024slimer}
Andrew Zamai, Andrea Zugarini, Leonardo Rigutini, Marco Ernandes, and Marco
  Maggini.
\newblock Show less, instruct more: Enriching prompts with definitions and
  guidelines for zero-shot {NER}.
\newblock \emph{arXiv preprint arXiv:2407.01272}, 2024.
\newblock URL \url{https://arxiv.org/abs/2407.01272v3}.

\bibitem[Zaratiana et~al.(2024)Zaratiana, Tomeh, Holat, and
  Charnois]{zaratiana2024gliner}
Urchade Zaratiana, Nadi Tomeh, Pierre Holat, and Thierry Charnois.
\newblock {GLiNER}: Generalist model for named entity recognition using
  bidirectional transformer.
\newblock In \emph{Proceedings of the 2024 Conference of the North American
  Chapter of the Association for Computational Linguistics (NAACL)}, 2024.
\newblock URL \url{https://aclanthology.org/2024.naacl-long.300/}.

\bibitem[Zhou et~al.(2024)Zhou, Zhang, Gu, Chen, and
  Poon]{zhou2024universalner}
Wenxuan Zhou, Sheng Zhang, Yu~Gu, Muhao Chen, and Hoifung Poon.
\newblock {UniversalNER}: Targeted distillation from large language models for
  open named entity recognition.
\newblock In \emph{The Twelfth International Conference on Learning
  Representations (ICLR)}, 2024.
\newblock URL \url{https://openreview.net/forum?id=r65xfUb76p}.

\bibitem[Zugarini et~al.(2023)Zugarini, Zamai, Ernandes, and
  Rigutini]{zugarini2023buster}
Andrea Zugarini, Andrew Zamai, Marco Ernandes, and Leonardo Rigutini.
\newblock {BUSTER}: a ``{BUS}iness transaction entity recognition'' dataset.
\newblock In \emph{Proceedings of the 2023 Conference on Empirical Methods in
  Natural Language Processing: Industry Track}, 2023.
\newblock URL \url{https://aclanthology.org/2023.emnlp-industry.57/}.

\end{thebibliography}

\end{document}